\documentclass[conference]{IEEEtran}
\IEEEoverridecommandlockouts
\usepackage{cite}
\usepackage{amsmath,amssymb,amsfonts}
\usepackage{algorithmic}
\usepackage{graphicx}
\usepackage{textcomp}
\usepackage{xcolor}
\usepackage{placeins}
\def\BibTeX{{\rm B\kern-.05em{\sc i\kern-.025em b}\kern-.08em
    T\kern-.1667em\lower.7ex\hbox{E}\kern-.125emX}}

\usepackage[colorlinks=true,
    citecolor=blue,
    linkcolor=blue,
    urlcolor=blue]{hyperref}

\begin{document}

\title{Evaluating Antimicrobial Resistance Prediction Across Bacterial Pathogens and Unseen Lineages 
}

\author{
\IEEEauthorblockN{Kshitiz Regmi}
\IEEEauthorblockA{
\textit{Department of Computer Science} \\
\textit{Georgia State University} \\
Atlanta, GA, USA \\
kregmi3@student.gsu.edu \\
ORCID: 0009-0007-4735-4323
}
}

\maketitle

\begin{abstract} 
Randomly splitting bacterial isolates into training and test sets does not account for genetic relationships between isolates.  Closely related bacteria often have many genes in common. This can cause us to overestimate how well patterns we discover apply to unseen bacterial types or lineages. In this study, we investigated the effect of this problem using association rule mining and antibiotic resistance prediction. We analyzed 4,775 unique isolates sampled from 1.84 million NCBI Pathogen Detection records across five bacterial species. Using multilocus sequence typing (MLST), we grouped closely related isolates into families and compared three data splitting strategies: random, sequence-type, and family-based splitting. On average, 86.8\% of test isolates had close relatives in the training set under random splitting and 68.0\% under sequence-type splitting, while family-based splitting eliminated this overlap. We applied the FP-Growth algorithm to discover resistance gene associations in the training set and evaluated their validity in the test set. Across the five species, median association rule retention averaged 81.5\%, 69.3\%, and 63.8\% under the three splitting strategies, respectively. We also evaluated four classification algorithms for predicting resistance to gentamicin and ciprofloxacin. Using only acquired resistance genes, balanced accuracy averaged across the four classifiers decreased from 91.3\% to 88.0\% for gentamicin and from 85.8\% to 70.5\% for ciprofloxacin when moving from random to family-based splitting.  Including point mutations raised the four-classifier average for ciprofloxacin to 87.9\% under family-based splitting. These findings highlight the importance of lineage-aware data splitting when evaluating whether gene associations and antibiotic resistance predictions generalize to unseen bacterial lineages.

\end{abstract}


\section{Introduction}

Antimicrobial resistance (AMR) makes bacterial infections increasingly 
difficult to treat. Public databases such as NCBI Pathogen Detection 
provide information on resistance genes identified in bacterial genomes, 
along with antimicrobial susceptibility testing (AST) results for a 
subset of these isolates \cite{ncbipd}. In this study, we use these data 
for two data mining tasks: association rule mining and classification.

Association rule mining is used to identify patterns that frequently 
occur together in a dataset. Previous studies have used association 
rule mining to investigate multidrug resistance patterns in 
chicken-associated \textit{E. coli} \cite{cazer2019shared}, 
cattle-associated \textit{Salmonella enterica} 
\cite{mosaddegh2024exploration}, cattle-associated \textit{E. coli} 
across the food supply chain \cite{glass2025analyzing}, and ESKAPEE 
pathogens \cite{rajendran2026exploring}. When applied to genomic 
data, association rule mining can identify acquired resistance genes 
that frequently occur together. Classification, on the other hand, 
uses genetic information to predict whether a bacterial isolate is 
resistant or susceptible to a particular antibiotic.

An important consideration in both tasks is the genetic relationship 
between bacterial isolates. Bacteria belonging to the same lineage 
share a common ancestor and often carry many of the same genes. 
When isolates are randomly divided into training and test sets, 
closely related isolates may appear in both sets. As a result, 
association rules may reflect shared ancestry, while classification 
models may learn patterns specific to certain lineages. This can 
lead to an overestimation of how well the results generalize to 
previously unseen bacterial lineages.

Previous studies have examined the limitations of random data 
splitting in AMR prediction and investigated alternative evaluation 
strategies that account for genetic relationships between isolates
\cite{10.3389/fcimb.2021.610348,hu2024assessing,yu2025biased,fistarol2025gene}.
Genetic relationships and gene co-occurrence have also been studied 
using methods such as Coinfinder and ReGAIN
\cite{whelan2020coinfinder,bring2026regain}. However, the effect of 
lineage-based data splitting on the generalizability of association 
rules discovered among AMR genes remains less explored.

In this study, we investigate this problem using data obtained from 
1.84 million NCBI Pathogen Detection records across five bacterial 
species. The association rule mining experiments use 916--975 
multilocus sequence typing (MLST) typed isolates per species, while 
the classification experiments use 709--1,041 isolates per 
species-antibiotic combination. MLST assigns sequence types to 
bacterial isolates based on the allelic profiles of housekeeping 
genes \cite{maiden1998multilocus}. The schemes used in this study 
contain seven loci. We construct bacterial families using 
single-linkage clustering by connecting sequence types that differ 
at only one locus.

For antibiotic resistance prediction, we select gentamicin and 
ciprofloxacin because their resistance mechanisms differ. Resistance 
to gentamicin is commonly associated with acquired genes encoding 
aminoglycoside-modifying enzymes \cite{ramirez2010aminoglycoside}, 
whereas resistance to ciprofloxacin is often associated with 
mutations in chromosomal genes \cite{hooper2015mechanisms}. This 
allows us to investigate how genetic relatedness affects prediction 
for antibiotics with different resistance mechanisms.

The main contribution of this study is to quantify how well 
association rules discovered among acquired resistance genes 
generalize to previously unseen bacterial families. We compare three 
data splitting strategies: random splitting, sequence-type splitting, 
and family-based splitting. We also evaluate how these splitting 
strategies affect the performance of antibiotic resistance prediction 
models.

The remainder of this report is organized as follows.
Section II describes the dataset, data preprocessing, 
data mining methods, and evaluation strategies. 
Section III presents the experimental results, and 
Section IV discusses the findings, limitations, and 
conclusions.

The source code is available at \url{https://github.com/kshitizregmi/amr-pattern-bacteria}.
The raw data are available from NCBI Pathogen Detection at
\url{https://ftp.ncbi.nlm.nih.gov/pathogen/Results/} (releases
PDG000000010.1963, PDG000000012.2572, PDG000000004.6418,
PDG000000002.4286 and PDG000000073.1325); the processed input
files used in the experiments are available at
\url{https://drive.google.com/file/d/11Xb_wl4BPOQERPIPzfSmfzd1m8gIPXlf}.

\section{Materials and Methods}

\subsection{Data Explanation and Characterization}

The data used in this study were obtained from the NCBI Pathogen 
Detection database \cite{ncbipd}. We selected five bacterial species: 
\textit{Acinetobacter baumannii}, \textit{Klebsiella pneumoniae}, 
\textit{Escherichia coli}, \textit{Salmonella enterica}, and 
\textit{Staphylococcus aureus}.

Each bacterial record contains an isolate identifier, genome assembly 
accession number, species name, collection date, geographical location, 
and antimicrobial resistance information. SNP cluster information was 
obtained from the corresponding cluster data provided by NCBI Pathogen 
Detection. Resistance information includes acquired resistance genes 
and resistance-associated point mutations identified using AMRFinderPlus 
\cite{feldgarden2021amrfinderplus}. For a subset of isolates, antimicrobial 
susceptibility testing (AST) results are also available.

The dataset contains categorical data, such as species names, geographical 
locations, resistance genes, and AST results, as well as temporal data 
in the form of collection dates. For data mining, the presence or absence 
of resistance genes and point mutations is represented using binary 
features.

To identify genetic relationships between bacterial isolates, we used 
genome assemblies obtained from NCBI and species-specific MLST allele 
sequences and profiles obtained from PubMLST \cite{jolley2018open}. 
Each MLST profile consists of seven allele identifiers that together 
define a sequence type (ST).

After filtering by species, the dataset contained 1,840,810 records. 
Removing repeated isolates resulted in 747,097 records, which were 
used for the initial association rule mining analysis. The lineage-aware 
association rule mining experiments used 4,775 successfully MLST-typed 
isolates across the five species.

For antibiotic resistance prediction, we used MLST-typed isolates with 
a clear resistant (R) or susceptible (S) laboratory result for 
ciprofloxacin or gentamicin. The distribution of resistant and 
susceptible isolates varies considerably across species and antibiotics, 
resulting in imbalanced classes in several datasets. 
Table~\ref{tab:data} summarizes the dataset sizes and class distributions.

\begin{table}[htbp]
\caption{Dataset Characterization Across Five Bacterial Species}
\label{tab:data}
\centering
\resizebox{\columnwidth}{!}{
\begin{tabular}{lrrrrrrr}
\hline
 & & & & \multicolumn{2}{c}{CIP} & \multicolumn{2}{c}{GEN} \\
\cline{5-6}\cline{7-8}
Species & Records & Dedup. & ARM & R & S & R & S \\
\hline
\textit{A. baumannii}  & 61,738  & 15,309  & 916 & 794 & 247 & 804 & 202 \\
\textit{K. pneumoniae} & 168,150 & 79,044  & 963 & 714 & 254 & 501 & 413 \\
\textit{E. coli}       & 522,015 & 323,508 & 971 & 183 & 793 & 167 & 766 \\
\textit{S. enterica}   & 910,458 & 217,127 & 975 & 60  & 919 & 105 & 858 \\
\textit{S. aureus}     & 178,449 & 112,109 & 950 & 38  & 671 & 100 & 856 \\
\hline
Total & 1,840,810 & 747,097 & 4,775 & 1,789 & 2,884 & 1,677 & 3,095 \\
\hline
\end{tabular}
}
\\[3pt]
\parbox{\columnwidth}{\footnotesize
Dedup.: records after repeat removal; ARM: MLST-typed isolates 
for lineage-aware association rule mining; CIP: ciprofloxacin; 
GEN: gentamicin; R: resistant; S: susceptible.}
\end{table}

\subsection{Data Preprocessing}

\textit{Data cleaning and integration:}
From the NCBI Pathogen Detection metadata, we selected seven 
attributes: isolate accession, genome assembly accession, 
scientific name, collection date, geographical location, AMR 
genotypes, and AST phenotypes. Each NCBI release covers an 
organism group, so records were retained only if their scientific 
name began with the target species name. For example, only 
\textit{Escherichia coli} records were retained from the 
\textit{Escherichia}/\textit{Shigella} release. Missing-value 
indicators such as ``not collected'', ``not provided'', and 
``unknown'' were converted to missing values. The collection year 
and country were extracted from the collection date and 
geographical location, respectively.

The metadata were combined with the SNP cluster assignments 
provided by NCBI using a left join on the isolate accession. 
Isolates without an assigned SNP cluster were treated as 
individual clusters using their isolate identifiers.

\textit{Removal of repeated isolates:}
Public genomic databases may contain many genetically similar 
isolates collected from the same location and time period. This 
can lead to the overrepresentation of certain bacterial lineages 
in association rule mining. To reduce this effect, we retained 
one isolate for each unique combination of SNP cluster, country, 
and collection year. Missing country values were assigned to an 
``unknown'' category, and missing collection years were assigned 
a value of 0 before grouping. This procedure was applied to the 
initial association rule mining dataset.

\textit{Processing of resistance genes:}
The AMR genotype field contains multiple resistance gene 
annotations separated by commas. These annotations were separated 
into individual gene entries, and repeated gene entries within 
each isolate were removed. Gene annotations containing 
\texttt{PARTIAL}, \texttt{MISTRANSLATION}, or \texttt{HMM} 
were excluded. Point mutations identified by the \texttt{POINT} 
annotation were separated from the acquired resistance genes.

Species-specific intrinsic resistance genes were also excluded to focus the analysis on acquired resistance patterns. For \textit{A. baumannii}, \textit{blaADC} variants and all \textit{blaOXA} alleles other than those on a curated list of acquired alleles were excluded, so that the acquired carbapenemases \textit{blaOXA-23}, \textit{blaOXA-24/40}, \textit{blaOXA-58}, \textit{blaOXA-72} and \textit{blaOXA-143} were retained while the intrinsic OXA-51-like alleles were removed. For \textit{K. pneumoniae}, intrinsic \textit{blaSHV} variants were excluded and the acquired extended-spectrum variants \textit{blaSHV-2}, \textit{blaSHV-2A}, \textit{blaSHV-5} and \textit{blaSHV-12} were retained. Table~\ref{tab:intrinsic} lists the genes excluded for each species.

\begin{table}[htbp]
\caption{Intrinsic Resistance Genes Excluded From Each Species}
\label{tab:intrinsic}
\centering
\begin{tabular}{llr}
\hline
Species & Gene & Isolates carrying it (\%) \\
\hline
\textit{A. baumannii}  & \textit{cxpE}          & 99.9 \\
                       & \textit{blaOXA}$^{a}$  & 99.4 \\
                       & \textit{amvA}          & 99.3 \\
                       & \textit{blaADC}$^{a}$  & 98.9 \\
                       & \textit{ant(3'')-IIa}$^{c}$ & 94.3 \\
\hline
\textit{K. pneumoniae} & \textit{emrD}          & 99.4 \\
                       & \textit{fosA}          & 95.5 \\
                       & \textit{blaSHV}$^{a,b}$ & 89.9 \\
                       & \textit{oqxA}$^{a}$    & 89.4 \\
                       & \textit{oqxB}$^{a}$    & 88.3 \\
\hline
\textit{E. coli}       & \textit{blaEC}$^{a}$   & 98.1 \\
                       & \textit{acrF}          & 83.5 \\
                       & \textit{mdtM}          & 83.3 \\
                       & \textit{emrD}          & 16.3 \\
\hline
\textit{S. enterica}   & \textit{mdsA}          & 96.4 \\
                       & \textit{mdsB}          & 96.3 \\
                       & \textit{fosA7}$^{a}$   &  4.1 \\
\hline
\textit{S. aureus}     & \textit{tet(38)}       & 99.7 \\
                       & \textit{mepA}          & 99.1 \\
\hline
\end{tabular}
\\[3pt]
\parbox{\columnwidth}{\footnotesize
$^{a}$All alleles of the family were matched and are reported as one entry
(\textit{blaOXA-66} and \textit{blaOXA-69} as \textit{blaOXA};
\textit{oqxB19} and \textit{oqxB25} as \textit{oqxB}).
For \textit{A. baumannii}, \textit{blaOXA} covers only the intrinsic
OXA-51-like alleles; the acquired carbapenemases
\textit{blaOXA-23}, \textit{blaOXA-24/40}, \textit{blaOXA-58},
\textit{blaOXA-72} and \textit{blaOXA-143} were retained.
$^{b}$The acquired extended-spectrum variants \textit{blaSHV-2},
\textit{blaSHV-2A}, \textit{blaSHV-5} and \textit{blaSHV-12} were retained.
$^{c}$\textit{ant(3'')-IIa} encodes an aminoglycoside
nucleotidyltransferase and was excluded as intrinsic to
\textit{A. baumannii} even though gentamicin is a prediction target in this
study. The exclusion rules also covered \textit{aac(6')-Iaa} in
\textit{S. enterica}, which matched no isolate and therefore removed no data.}
\end{table}

\textit{Isolate selection and MLST assignment:}
For lineage-aware association rule mining, one representative 
isolate was selected per SNP cluster, followed by random sampling 
of 1,000 isolates per species. For \textit{A. baumannii}, sampling 
was restricted to isolates carrying exactly one chromosomal 
\textit{blaOXA} allele. For \textit{K. pneumoniae}, isolates were 
required to carry exactly one chromosomal \textit{blaSHV} allele 
and one \textit{oqxB} allele. These criteria were retained from 
a preliminary analysis that used these genes as lineage markers.

Genome assemblies were downloaded from NCBI, and reference allele 
sequences and sequence-type profiles were obtained from the 
corresponding MLST schemes \cite{jolley2018open}. Both strands 
of each genome assembly were searched for exact, full-length 
matches to the reference allele sequences. A sequence type (ST) 
was assigned when exactly one allele was identified at each 
of the seven loci and the resulting allelic profile matched 
a known sequence type. Isolates without a valid sequence-type 
assignment were excluded from the lineage-aware experiments.

For classification, a separate set of isolates with available 
AST results for ciprofloxacin or gentamicin was selected for 
MLST assignment. All eligible isolates were selected for 
\textit{A. baumannii}, \textit{K. pneumoniae}, and 
\textit{S. aureus}, while 1,000 isolates were randomly selected 
for each of \textit{E. coli} and \textit{S. enterica}.

\textit{Construction of bacterial families:}
Each sequence type was represented by a vector of seven allele 
identifiers. To group related sequence types, we calculated 
the pairwise Hamming distance between their allelic profiles. 
For two sequence types $s_i$ and $s_j$, the normalized 
Hamming distance is defined as

\begin{equation}
d(s_i,s_j) =
\frac{1}{7}\sum_{k=1}^{7}
\mathbb{I}(s_{ik} \neq s_{jk}),
\end{equation}

where $\mathbb{I}$ is an indicator function that equals 1 
when the allele identifiers differ and 0 otherwise.

Single-linkage hierarchical clustering was applied using a 
distance threshold of $1.5/7$. Since the allelic distances 
occur in multiples of $1/7$, this connects sequence types 
that differ at only one locus. Each resulting cluster was 
defined as a bacterial family. Consequently, sequence types 
belonging to different families differ at a minimum of two loci.

\textit{Feature transformation and selection:}
Resistance gene annotations were transformed into a binary 
matrix, where each row represents a bacterial isolate and 
each column represents a resistance gene. A value of 1 
indicates that the gene was detected, while 0 indicates 
that it was not detected.

For association rule mining, acquired resistance genes 
present in 2--90\% of the isolates were retained. This 
excluded genes with insufficient observations and genes 
with limited variation across isolates. The prevalence 
filter was applied to the corresponding dataset before 
train-test splitting.

For classification, duplicate genome assembly accessions 
were removed. SNP-cluster-based repeat removal was not 
applied to the classification data. For each antibiotic, 
only resistant (\texttt{R}) and susceptible (\texttt{S}) 
AST entries were considered. Isolates with at least one 
such entry and no conflicting \texttt{R} and \texttt{S} 
results were retained. Other AST categories were ignored. 
Resistant isolates were assigned a class label of 1, and 
susceptible isolates were assigned a label of 0.

Two feature matrices were constructed: acquired resistance 
genes only, and acquired resistance genes combined with 
point mutations. During each model fit, features present 
in fewer than 1\% of the training isolates were excluded. 
Feature selection was performed using only the training 
data for each fit.

\subsection{Data Analysis/Mining}

Two data mining tasks were performed independently for each 
bacterial species: association rule mining to identify 
relationships between acquired resistance genes and classification 
to predict antibiotic resistance.

\subsubsection{Association Rule Mining}

Each bacterial isolate was treated as a transaction, and the 
acquired resistance genes detected in that isolate were treated 
as items. An association rule is represented as $A \rightarrow B$, 
where $A$ and $B$ are non-overlapping sets of genes, referred to 
as the antecedent and consequent, respectively 
\cite{agrawal1993mining}.

Three measures were used to identify strong association rules: 
support, confidence, and lift.

Support measures the proportion of isolates carrying both 
gene sets:

\begin{equation}
\mathrm{Support}(A \rightarrow B) =
\frac{n(A \cup B)}{N}
\end{equation}

Confidence measures the proportion of isolates carrying $A$ 
that also carry $B$:

\begin{equation}
\mathrm{Confidence}(A \rightarrow B) =
\frac{n(A \cup B)}{n(A)}
\end{equation}

Lift measures how frequently $A$ and $B$ occur together 
relative to what would be expected if they were independent:

\begin{equation}
\mathrm{Lift}(A \rightarrow B) =
\frac{\mathrm{Confidence}(A \rightarrow B)}
{n(B)/N}
\end{equation}

Here, $N$ represents the total number of isolates, and $n(X)$ 
represents the number of isolates containing every gene in 
the itemset $X$. A lift greater than 1 indicates a positive 
association between the antecedent and consequent.

The Frequent Pattern Growth (FP-Growth) algorithm was used 
to identify frequent gene combinations 
\cite{han2004mining}. Unlike Apriori, FP-Growth does not 
explicitly generate candidate itemsets. Instead, it compresses 
transactions into a frequent-pattern tree and recursively 
mines frequent itemsets.

FP-Growth was selected because the initial datasets contain 
a large number of bacterial isolates. The algorithm was 
implemented using the Python mlxtend library 
\cite{raschka2018mlxtend}.

Association rules were generated using the parameters shown 
in Table~\ref{tab:arm_parameters}.

\begin{table}[htbp]
\caption{Association Rule Mining Parameters}
\label{tab:arm_parameters}
\centering
\begin{tabular}{lc}
\hline
\textbf{Parameter} & \textbf{Value} \\
\hline
Minimum support & 0.02 \\
Minimum confidence & 0.80 \\
Minimum lift & 1.50 \\
Maximum itemset size & 3 \\
\hline
\end{tabular}
\end{table}

The minimum support requires a gene combination to occur in 
at least 2\% of the isolates. The minimum confidence requires 
at least 80\% of isolates carrying the antecedent to also 
carry the consequent. The minimum lift requires the observed 
co-occurrence to be at least 1.5 times the expected 
co-occurrence under independence.

Association rules were first identified using the larger 
datasets obtained after repeat removal. Subsequently, the 
MLST-typed datasets were used to investigate how well rules 
discovered in one group of isolates generalize to other 
bacterial lineages.

\subsubsection{Antibiotic Resistance Classification}

Antibiotic resistance prediction was formulated as a binary 
classification problem. Given the resistance genes and point 
mutations detected in a bacterial isolate, the objective was 
to predict whether the isolate was resistant or susceptible 
to a particular antibiotic.

Separate classification models were trained for each bacterial 
species and antibiotic. Four classification algorithms were 
selected to compare linear and nonlinear approaches.

\begin{itemize}

\item \textit{Logistic Regression (LR):}
A linear classification algorithm that estimates the 
probability of resistance using a weighted combination of 
input features.

\item \textit{Linear Support Vector Machine (SVM):}
A classification algorithm that identifies a linear decision 
boundary by maximizing the margin between resistant and 
susceptible isolates.

\item \textit{Random Forest (RF):}
An ensemble classification algorithm that combines multiple 
decision trees trained using randomized samples and feature 
subsets. It can capture nonlinear relationships and 
interactions between genetic features.

\item \textit{Histogram Gradient Boosting (HGB):}
An ensemble algorithm that constructs decision trees 
sequentially, with each successive tree improving the 
predictions of the existing ensemble. Histogram-based 
feature binning is used to improve computational efficiency.

\end{itemize}

The linear models were selected to evaluate whether resistance 
could be predicted using linear combinations of genetic 
features, while the tree-based models were selected to capture 
more complex relationships and interactions between genes 
and mutations.

All four classifiers were implemented using scikit-learn 
\cite{JMLR:v12:pedregosa11a}. Balanced class weights were 
used to account for the unequal numbers of resistant and 
susceptible isolates. Default model settings were retained, 
except that the maximum number of iterations for logistic 
regression and linear SVM was increased to 5,000. No 
hyperparameter tuning was performed.

For each classifier, two feature configurations were evaluated:

\begin{itemize}
\item \textbf{G:} Acquired resistance genes only.
\item \textbf{G+M:} Acquired resistance genes and point mutations.
\end{itemize}

Both feature configurations were evaluated for ciprofloxacin 
and gentamicin. This comparison was designed to investigate 
whether including point mutations improves the generalizability 
of resistance prediction across bacterial lineages.

\subsection{Evaluation and Interpretations}

\subsubsection{Data Splitting Strategies}

To investigate the effect of genetic relatedness on the 
generalizability of data mining results, three data splitting 
strategies were evaluated:

\begin{itemize}

\item \textit{Random splitting:}
Individual isolates were randomly assigned to the training 
and test sets without considering their genetic relationships.

\item \textit{Sequence-type (ST) splitting:}
Isolates belonging to the same sequence type were assigned 
entirely to either the training or test set. However, closely 
related sequence types could still appear in both sets.

\item \textit{Family-based splitting:}
All isolates belonging to the same bacterial family were 
assigned entirely to either the training or test set. This 
prevents sequence types differing at zero or one MLST locus 
from appearing in both sets.

\end{itemize}

For the group-based splitting strategies, groups were randomly 
ordered and assigned to the training set until the target 
training proportion was approached. Groups larger than the 
target test set size were always assigned to the training set. 
Therefore, the actual training and test proportions could vary 
depending on the sizes of the bacterial groups.

\subsubsection{Evaluation of Genetic Relatedness}

To measure genetic overlap between training and test sets, 
we calculated the percentage of test isolates that had at 
least one closely related isolate in the training set.

A test isolate was considered closely related to a training 
isolate if their MLST profiles differed at no more than one 
of the seven loci. The genetic overlap was calculated as

\begin{equation}
O = \frac{N_{\mathrm{related}}}{N_{\mathrm{test}}}
\times 100,
\end{equation}

where $N_{\mathrm{related}}$ is the number of test isolates 
with at least one close relative in the training set, and 
$N_{\mathrm{test}}$ is the total number of test isolates.

This procedure was repeated 50 times for each splitting 
strategy, and the mean percentage was reported. A higher 
percentage indicates greater genetic overlap between the 
training and test sets.

\subsubsection{Evaluation of Association Rules}

For each splitting strategy, approximately 70\% of the 
MLST-typed isolates were assigned to the training set and 
30\% to the test set. Association rules were discovered 
using only the training isolates and subsequently evaluated 
on the test isolates.

For a rule $A \rightarrow B$, test confidence was calculated 
as the proportion of test isolates carrying gene set $A$ 
that also carried gene set $B$.

A rule was considered evaluable only if at least five test 
isolates carried its antecedent. This condition was applied 
to avoid evaluating rules supported by very few observations.

An evaluable rule was considered to remain valid if its 
confidence in the test set was at least 0.80. The rule 
retention rate was calculated as

\begin{equation}
\mathrm{Retention} =
\frac{N_{\mathrm{valid}}}{N_{\mathrm{evaluable}}}
\times 100,
\end{equation}

where $N_{\mathrm{valid}}$ is the number of evaluable rules 
satisfying the test confidence threshold, and 
$N_{\mathrm{evaluable}}$ is the total number of evaluable 
rules.

A total of 200 train-test splits were attempted for each 
splitting strategy and bacterial species. Splits without 
evaluable rules were excluded from the retention rate 
calculation. The median and interquartile range were used 
to summarize rule retention across the repeated splits.

\subsubsection{Classification Validation}

For antibiotic resistance prediction, approximately 20\% 
of the isolates were reserved as a held-out test set, while 
the remaining 80\% were used for model development and 
cross-validation.

Under random splitting, stratified sampling was used to 
preserve the proportions of resistant and susceptible 
isolates. Under ST and family-based splitting, complete 
groups were assigned to either the development or test set.

Because resistant isolates may be concentrated within a 
small number of bacterial lineages, group-based test sets 
were accepted only if they contained between 10\% and 30\% 
of all resistant isolates. Previously used group-based 
test sets were also excluded.

Five-fold stratified cross-validation was performed on the 
development set. For ST and family-based splitting, 
stratified group cross-validation was used to prevent 
members of the same group from appearing in both the 
training and validation folds.

After cross-validation, each model was trained on the 
complete development set and evaluated on the held-out 
test set. This procedure was repeated up to 10 times for 
each splitting strategy. A valid test set was found for every  repeat, so all 10 repeats were completed.

\subsubsection{Classification Evaluation Metrics}

Because the numbers of resistant and susceptible isolates 
were unequal, classification accuracy alone was not 
considered sufficient for evaluating model performance. 
Three evaluation metrics were used.

\textit{Balanced accuracy:}
Balanced accuracy gives equal importance to the resistant 
and susceptible classes and is calculated as

\begin{equation}
\mathrm{BA} =
\frac{1}{2}
\left(
\frac{TP}{TP+FN} +
\frac{TN}{TN+FP}
\right),
\end{equation}

where $TP$, $TN$, $FP$, and $FN$ represent true positives, 
true negatives, false positives, and false negatives, 
respectively. Resistant isolates were treated as the 
positive class.

\textit{ROC AUC:}
The area under the receiver operating characteristic curve 
measures the ability of a classifier to distinguish between 
resistant and susceptible isolates across different decision 
thresholds. A value of 0.5 indicates random ranking, while 
a value of 1 indicates perfect discrimination.

\textit{Average precision (AP):}
Average precision summarizes the precision-recall relationship 
across classification thresholds. Precision and recall are 
defined as

\begin{equation}
\mathrm{Precision} = \frac{TP}{TP+FP},
\end{equation}

\begin{equation}
\mathrm{Recall} = \frac{TP}{TP+FN}.
\end{equation}

Average precision is particularly useful when resistant 
isolates represent a small proportion of the dataset. Its 
baseline corresponds to the proportion of resistant isolates 
in the test set.

Classification performance was summarized using the mean 
and standard deviation across repeated experiments. Confusion 
matrices were also constructed by aggregating prediction 
counts across repeats to examine the types of classification 
errors.

\subsubsection{Feature Importance}

To investigate which resistance genes and point mutations 
contributed to classification, a separate random forest 
model was trained on all labeled isolates for each species 
and antibiotic using the combined gene and mutation features.

Features present in fewer than 1\% of the isolates were 
excluded. Impurity-based feature importance was extracted 
from the trained model and expressed as a percentage of 
the total feature importance.

The total importance assigned to acquired resistance genes 
and point mutations was compared between ciprofloxacin 
and gentamicin. This analysis was performed to interpret 
the models rather than estimate their predictive performance.

\section{Results}

\subsection{Association Rule Discovery}

The number of acquired resistance genes satisfying the prevalence 
criteria and the number of discovered association rules varied 
considerably across the five bacterial species. 
Table~\ref{tab:rule_summary} presents the results obtained from 
the datasets after SNP-cluster-based repeat removal.

\begin{table}[!t]
\caption{Summary of Association Rule Discovery}
\label{tab:rule_summary}
\centering
\begin{tabular}{lrrr}
\hline
Species & Isolates & Genes & Rules \\
\hline
\textit{A. baumannii}  & 15,309  & 40 & 1,218 \\
\textit{K. pneumoniae} & 79,044  & 58 & 1,019 \\
\textit{E. coli}       & 323,508 & 37 & 350 \\
\textit{S. enterica}   & 217,127 & 11 & 12 \\
\textit{S. aureus}     & 112,109 & 27 & 447 \\
\hline
\end{tabular}
\end{table}

The largest number of association rules was discovered in 
\textit{A. baumannii}, followed by \textit{K. pneumoniae}. 
Although \textit{S. enterica} had the second-largest dataset 
after repeat removal, only 12 association rules satisfied 
the specified support, confidence, and lift thresholds.

Among the most frequently observed associations were the 
streptomycin resistance genes \textit{aph(3'')-Ib} and 
\textit{aph(6)-Id}. An association between these genes was 
identified in four of the five bacterial species.

\subsection{Genetic Overlap Between Training and Test Sets}

Table~\ref{tab:overlap} presents the percentage of test 
isolates with at least one closely related isolate in the 
training set under the three splitting strategies.

\begin{table}[!t]
\caption{Test Isolates with Close Relatives in Training (\%)}
\label{tab:overlap}
\centering
\begin{tabular}{lrrr}
\hline
Species & Random & ST & Family \\
\hline
\textit{A. baumannii}  & 86.6 & 69.9 & 0.0 \\
\textit{K. pneumoniae} & 84.2 & 69.7 & 0.0 \\
\textit{E. coli}       & 82.0 & 60.9 & 0.0 \\
\textit{S. enterica}   & 84.0 & 52.1 & 0.0 \\
\textit{S. aureus}     & 97.1 & 87.4 & 0.0 \\
\hline
Mean & 86.8 & 68.0 & 0.0 \\
\hline
\end{tabular}
\end{table}

Under random splitting, between 82.0\% and 97.1\% of test 
isolates had close relatives in the training set. ST-based 
splitting reduced this overlap, but between 52.1\% and 87.4\% 
of test isolates still had close relatives in training.

Family-based splitting eliminated this overlap according to 
the MLST-based definition of genetic relatedness. These 
results show that separating isolates by sequence type alone 
does not prevent closely related isolates from appearing 
in both sets.

\subsection{Generalizability of Association Rules}

\begin{figure*}[!t]
\centering
\includegraphics[width=\textwidth]{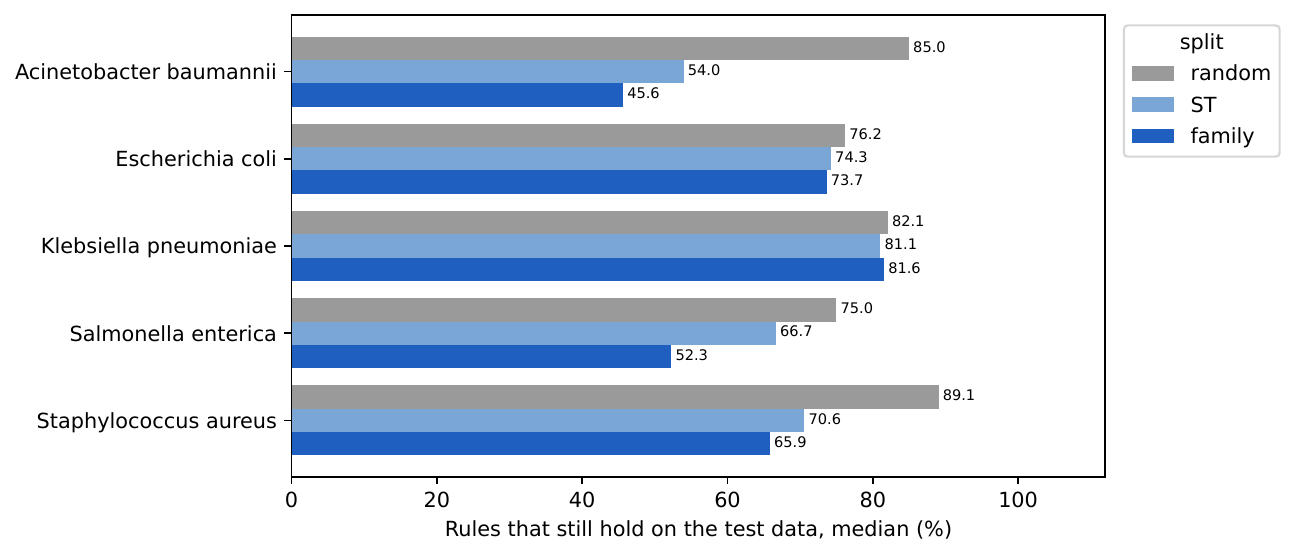}
\caption{Median association rule retention across five bacterial
species under random, ST, and family-based splitting.}
\label{fig:rule_retention}
\end{figure*}

Figure~\ref{fig:rule_retention} compares the median percentage 
of association rules that remained valid under the three 
splitting strategies.

Under random splitting, the median rule retention rates 
ranged from 75.0\% to 89.1\%. Under family-based splitting, 
these rates ranged from 45.6\% to 81.6\%.

The largest decrease was observed in \textit{A. baumannii}, 
where rule retention decreased from 85.0\% to 45.6\%. 
A decrease was also observed in \textit{S. aureus}, from 
89.1\% to 65.9\%, and in \textit{S. enterica}, from 
75.0\% to 52.3\%.

In contrast, \textit{E. coli} and \textit{K. pneumoniae} 
showed relatively small decreases of 2.5 and 0.5 percentage 
points, respectively.

Across the five species, the mean of the species-level 
median retention rates decreased from 81.5\% under random 
splitting to 63.8\% under family-based splitting.

\begin{figure*}[!t]
\centering
\includegraphics[width=\textwidth]{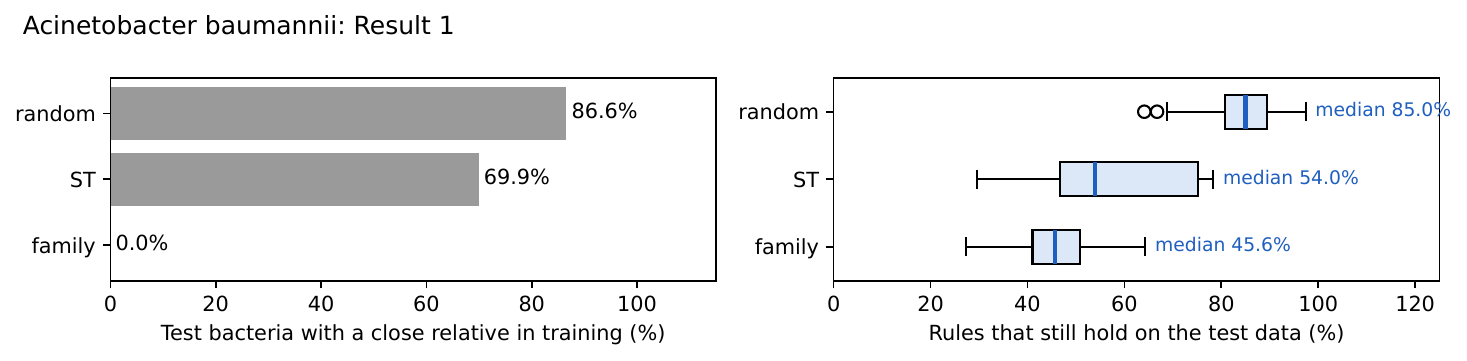}
\caption{Genetic overlap and association rule retention in
\textit{A. baumannii}. The left panel shows the mean percentage
of test isolates with close relatives in training across 50
splits. The right panel shows the distribution of rule retention
rates across 200 attempted train-test splits per splitting
strategy.}
\label{fig:ab_result1}
\end{figure*}

Figure~\ref{fig:ab_result1} illustrates the relationship 
between the splitting strategy, genetic overlap, and rule 
retention in \textit{A. baumannii}. The median proportion 
of retained rules decreased as genetic overlap between 
training and test isolates was reduced.

\subsection{Antibiotic Resistance Prediction}

\begin{figure*}[!t]
\centering
\includegraphics[width=\textwidth]{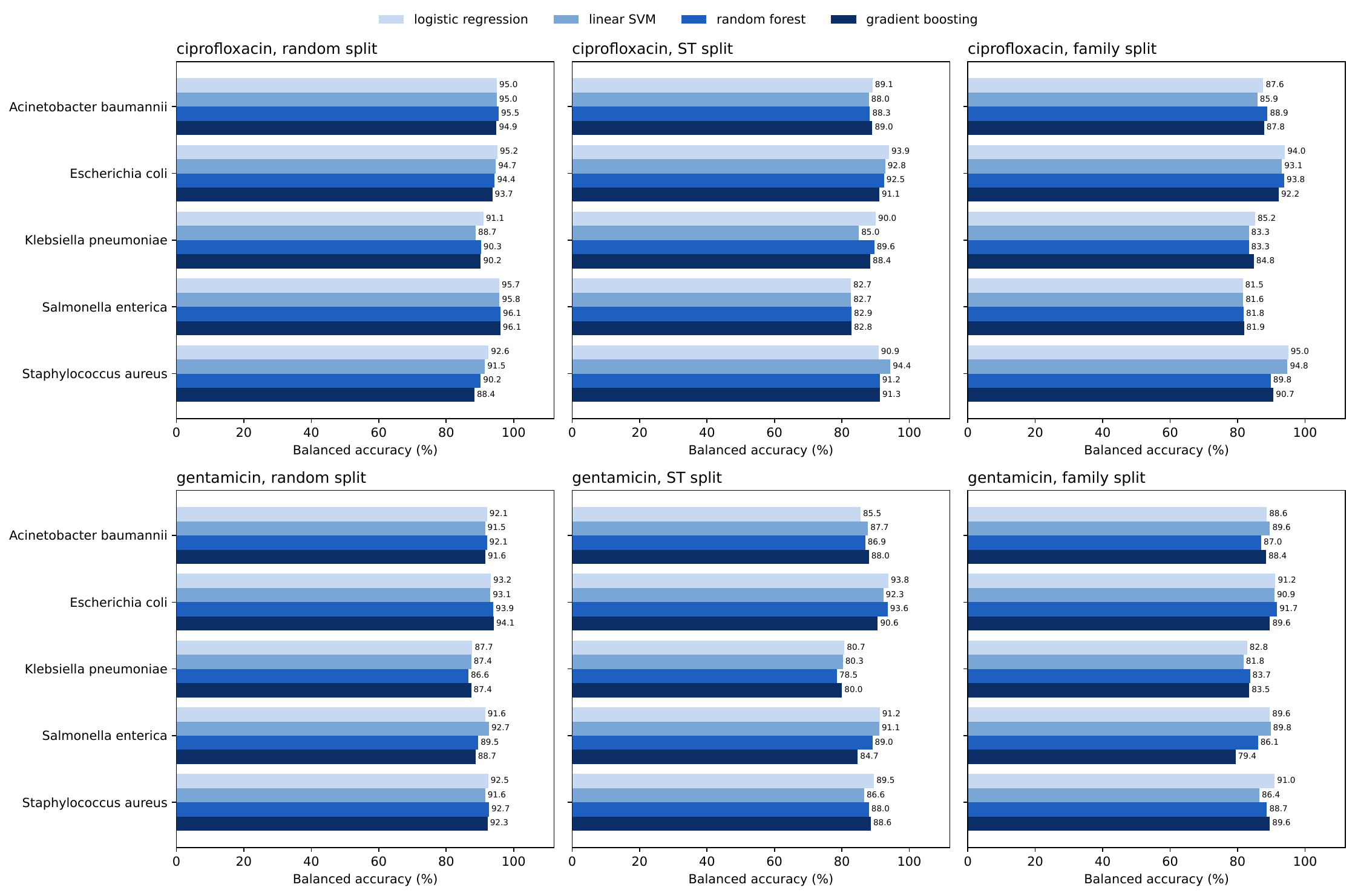}
\caption{Mean test balanced accuracy of logistic regression,
linear SVM, random forest, and histogram gradient boosting
for ciprofloxacin and gentamicin across five bacterial species
and three splitting strategies, using acquired resistance
genes and point mutations.}
\label{fig:classification}
\end{figure*}

Figure~\ref{fig:classification} presents the mean test 
balanced accuracy of the four classifiers using acquired 
resistance genes and point mutations.

Under family-based splitting, ciprofloxacin prediction 
achieved mean balanced accuracy values between 81.5\% 
and 95.0\% across the four classifiers and five species. 
For gentamicin, the corresponding values ranged from 
79.4\% to 91.7\%.

Similar patterns were observed across linear and tree-based 
classifiers. However, prediction performance varied 
depending on the bacterial species, antibiotic, and 
splitting strategy.

\subsection{Effect of Including Point Mutations}

To examine the contribution of point mutations, random 
forest prediction performance was compared using acquired 
resistance genes only (G) and acquired resistance genes 
combined with point mutations (G+M).

\begin{table*}[!t]
\caption{Random Forest Test Balanced Accuracy (\%)}
\label{tab:rf_results}
\centering
\begin{tabular}{llrrrrrr}
\hline
 & & \multicolumn{3}{c}{Genes Only} 
   & \multicolumn{3}{c}{Genes + Mutations} \\
\cline{3-5}\cline{6-8}
Antibiotic & Species & Random & ST & Family 
                    & Random & ST & Family \\
\hline
Ciprofloxacin & \textit{A. baumannii}
& 92.5 & 85.9 & 79.7 & 95.5 & 88.3 & 88.9 \\
& \textit{K. pneumoniae}
& 84.8 & 80.5 & 77.7 & 90.3 & 89.6 & 83.3 \\
& \textit{E. coli}
& 84.6 & 76.6 & 74.4 & 94.4 & 92.5 & 93.8 \\
& \textit{S. enterica}
& 93.1 & 49.9 & 49.8 & 96.1 & 82.9 & 81.8 \\
& \textit{S. aureus}
& 72.4 & 63.1 & 68.6 & 90.2 & 91.2 & 89.8 \\
\hline
Gentamicin & \textit{A. baumannii}
& 92.0 & 89.8 & 88.3 & 92.1 & 86.9 & 87.0 \\
& \textit{K. pneumoniae}
& 86.7 & 81.0 & 83.7 & 86.6 & 78.5 & 83.7 \\
& \textit{E. coli}
& 95.5 & 93.1 & 93.0 & 93.9 & 93.6 & 91.7 \\
& \textit{S. enterica}
& 89.3 & 89.2 & 86.6 & 89.5 & 89.0 & 86.1 \\
& \textit{S. aureus}
& 92.9 & 89.8 & 89.4 & 92.7 & 88.0 & 88.7 \\
\hline
\end{tabular}
\end{table*}

When only acquired resistance genes were used,  the mean random forest balanced accuracy across the five species decreased from 
85.5\% to 70.0\% for ciprofloxacin and from 91.3\% to 
88.2\% for gentamicin when moving from random to family-based 
splitting.

The largest decrease was observed for ciprofloxacin prediction 
in \textit{S. enterica}, where balanced accuracy decreased 
from 93.1\% to 49.8\%. Under family-based splitting, these test sets contained an 
average of six resistant isolates per repeat, so this estimate 
is correspondingly uncertain.

Including point mutations improved ciprofloxacin prediction 
under family-based splitting in all five species. In 
\textit{S. enterica}, balanced accuracy increased from 
49.8\% to 81.8\%. In contrast, including point mutations did not improve gentamicin prediction: balanced accuracy was unchanged in \textit{K. pneumoniae} and 0.5--1.3 percentage points lower in the other four species.

\begin{figure*}[!t]
\centering
\includegraphics[width=\textwidth]{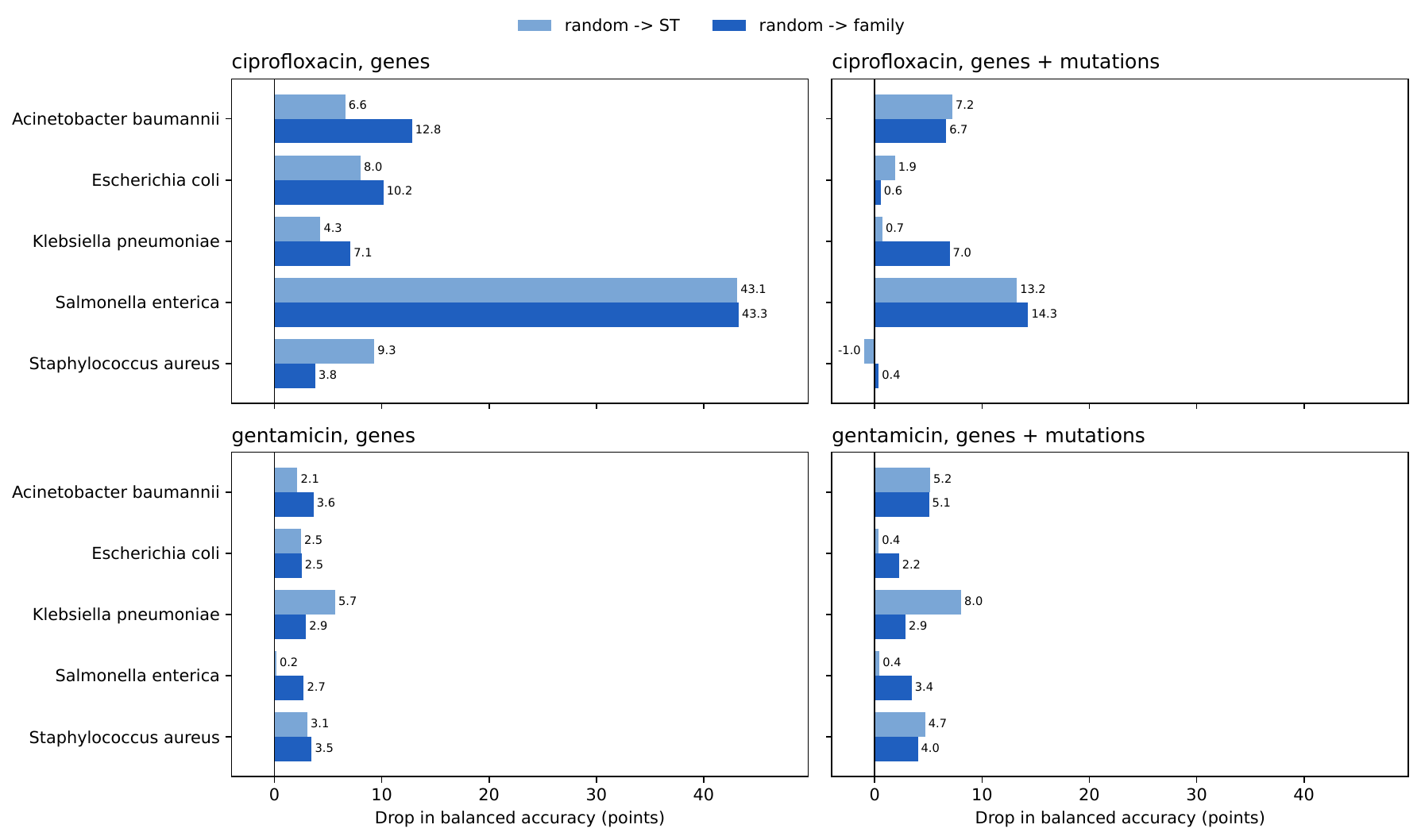}
\caption{Decrease in random forest test balanced accuracy
relative to random splitting for ciprofloxacin and gentamicin,
using acquired resistance genes only and acquired resistance
genes combined with point mutations. Differences are expressed
in percentage points.}
\label{fig:performance_drop}
\end{figure*}

Figure~\ref{fig:performance_drop} shows that the decrease 
in balanced accuracy under family-based splitting was 
generally larger for ciprofloxacin than for gentamicin 
when only acquired resistance genes were used. Including 
point mutations reduced this decrease for ciprofloxacin,
particularly in \textit{A. baumannii}, \textit{E. coli},
\textit{S. enterica}, and \textit{S. aureus}.

\subsection{Classification Error Analysis}

\begin{figure*}[!t]
\centering
\includegraphics[width=\textwidth]{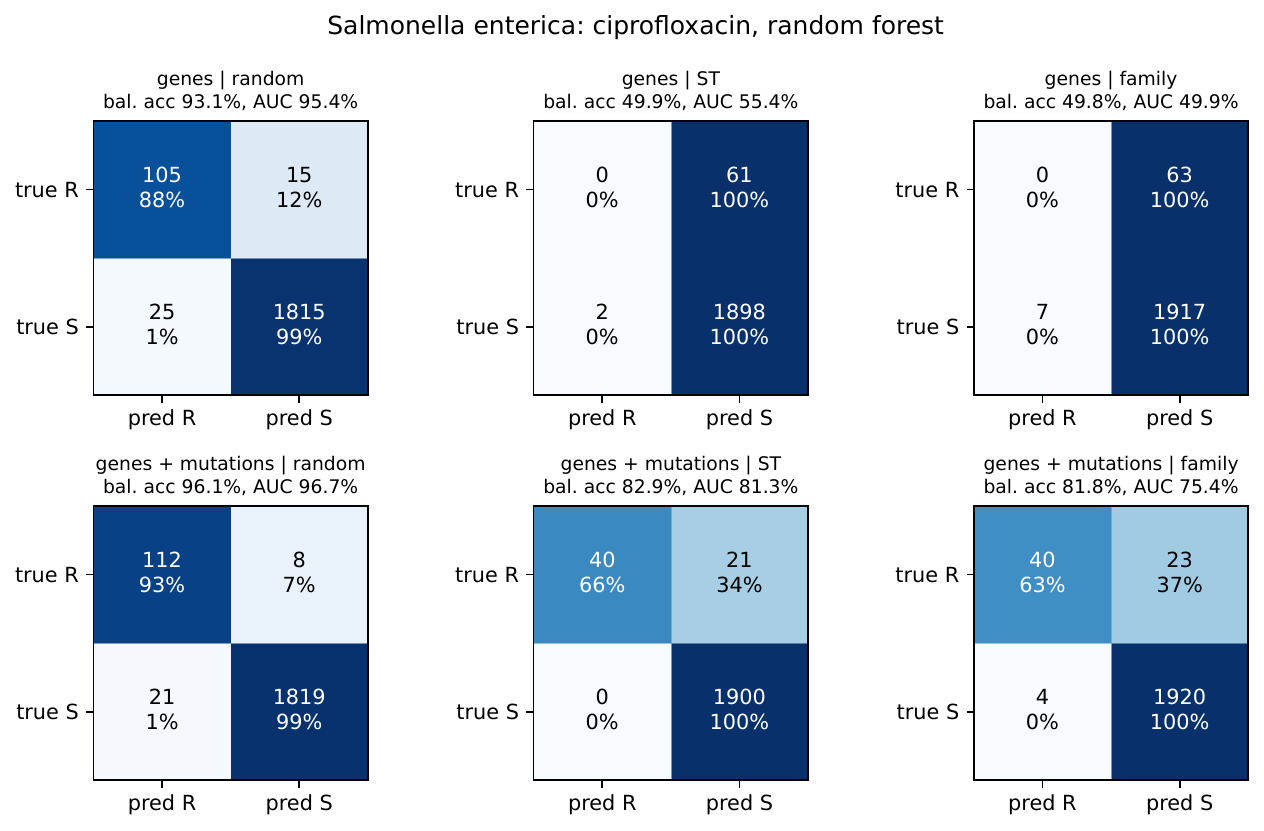}
\caption{Aggregated confusion matrices for ciprofloxacin
prediction in \textit{S. enterica} using random forest.
The rows compare the two feature configurations, while
the columns compare the three splitting strategies.
Prediction counts are aggregated across repeated
held-out test sets.}
\label{fig:confusion}
\end{figure*}

To examine the classification errors in more detail, 
Figure~\ref{fig:confusion} presents the confusion matrices 
for ciprofloxacin prediction in \textit{S. enterica} 
using random forest.

Using acquired resistance genes only, the classifier 
correctly classified 105 of 120 resistant test observations 
under random splitting. However, under family-based 
splitting, none of the 63 resistant test observations 
were correctly classified.

After including point mutations, the classifier correctly 
classified 40 of the 63 resistant test observations under 
family-based splitting.

The other evaluation metrics showed a similar pattern. 
With acquired resistance genes only, ROC AUC decreased 
from 95.4\% to 49.9\%, and average precision decreased 
from 88.5\% to 3.4\% under family-based splitting. 
After including point mutations, these values increased 
to 75.4\% and 65.9\%, respectively.

\subsection{Feature Importance}

Table~\ref{tab:mutation_importance} presents the percentage 
of random forest feature importance attributed to point 
mutations for each bacterial species and antibiotic.

\begin{table}[!t]
\caption{Feature Importance Attributed to Point Mutations (\%)}
\label{tab:mutation_importance}
\centering
\begin{tabular}{lrr}
\hline
Species & Ciprofloxacin & Gentamicin \\
\hline
\textit{A. baumannii}  & 33.2 & 18.8 \\
\textit{K. pneumoniae} & 40.3 & 12.0 \\
\textit{E. coli}       & 60.0 & 14.7 \\
\textit{S. enterica}   & 40.0 & 0.9 \\
\textit{S. aureus}     & 69.6 & 14.9 \\
\hline
\end{tabular}
\end{table}

For ciprofloxacin, point mutations accounted for 
33.2--69.6\% of total feature importance across the five 
species. For gentamicin, point mutations accounted for 
only 0.9--18.8\%.

\begin{figure*}[!t]
\centering
\includegraphics[width=\textwidth]{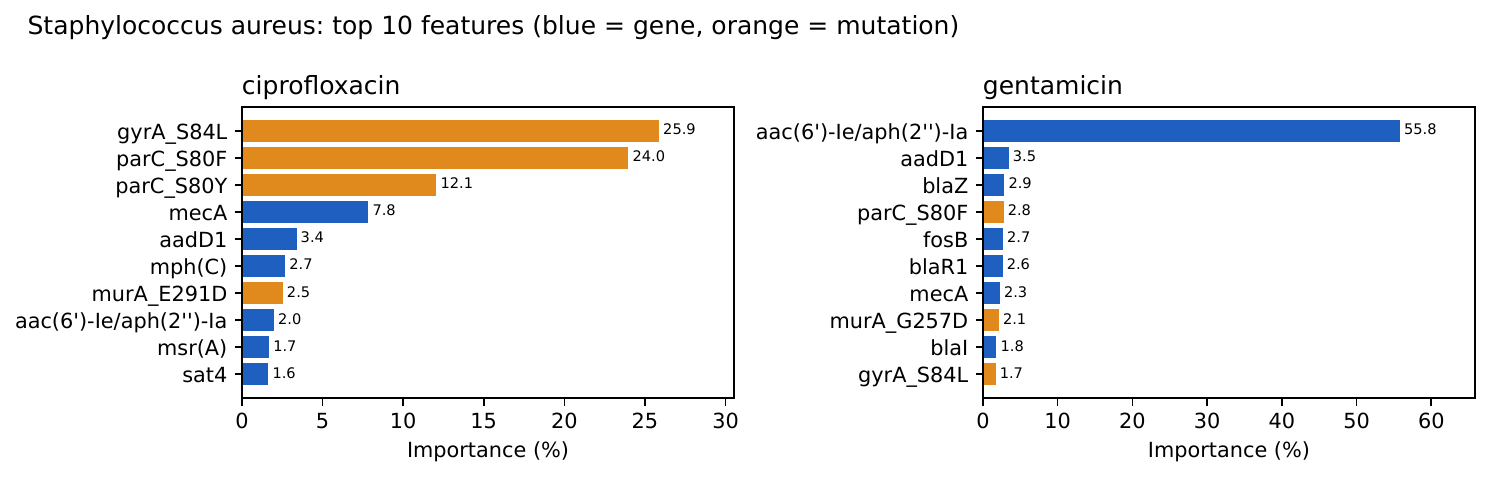}
\caption{Ten most important features identified by random
forest for ciprofloxacin and gentamicin prediction in
\textit{S. aureus}. Blue bars represent acquired resistance
genes, and orange bars represent point mutations.}
\label{fig:importance}
\end{figure*}

Figure~\ref{fig:importance} shows this difference in 
\textit{S. aureus}. The most important features for 
ciprofloxacin prediction included point mutations in 
\textit{gyrA} and \textit{parC}. In comparison, the 
acquired resistance gene \textit{aac(6')-Ie/aph(2'')-Ia} 
accounted for 55.8\% of the total feature importance for 
gentamicin prediction.

\subsection{Cross-Validation and Held-Out Test Performance}

Table~\ref{tab:validation} compares five-fold cross-validation 
and held-out test balanced accuracy for random forest using 
acquired resistance genes and point mutations.

\begin{table}[!t]
\caption{Cross-Validation and Test Balanced Accuracy (\%)}
\label{tab:validation}
\centering
\resizebox{\columnwidth}{!}{
\begin{tabular}{llrrrr}
\hline
& & \multicolumn{2}{c}{Random}
  & \multicolumn{2}{c}{Family} \\
\cline{3-4}\cline{5-6}
Drug & Species & CV & Test & CV & Test \\
\hline
CIP & \textit{A. baumannii}  & 94.1 & 95.5 & 82.6 & 88.9 \\
    & \textit{K. pneumoniae} & 89.5 & 90.3 & 87.8 & 83.3 \\
    & \textit{E. coli}       & 93.9 & 94.4 & 93.5 & 93.8 \\
    & \textit{S. enterica}   & 96.1 & 96.1 & 49.5 & 81.8 \\
    & \textit{S. aureus}     & 90.6 & 90.2 & 87.2 & 89.8 \\
\hline
GEN & \textit{A. baumannii}  & 90.2 & 92.1 & 81.0 & 87.0 \\
    & \textit{K. pneumoniae} & 86.8 & 86.6 & 79.3 & 83.7 \\
    & \textit{E. coli}       & 92.5 & 93.9 & 91.8 & 91.7 \\
    & \textit{S. enterica}   & 89.6 & 89.5 & 87.8 & 86.1 \\
    & \textit{S. aureus}     & 89.0 & 92.7 & 87.4 & 88.7 \\
\hline
\end{tabular}
}
\\[3pt]
\parbox{\columnwidth}{\footnotesize
CIP: ciprofloxacin; GEN: gentamicin;
CV: five-fold cross-validation;
Test: held-out test performance.}
\end{table}

Under random splitting, cross-validation and held-out test 
balanced accuracy were similar across the five species. 
Larger differences were observed under family-based 
splitting in some datasets.

The largest difference occurred for ciprofloxacin prediction 
in \textit{S. enterica}, where family-based cross-validation 
achieved 49.5\% balanced accuracy compared with 81.8\% 
on the held-out test set.

These results show that the evaluation of prediction 
performance depends on both the splitting strategy and 
the distribution of bacterial families within the 
development and test datasets.

\section{Discussion and Conclusion}

\subsection{Discussion}

The results demonstrate that genetic relationships between 
bacterial isolates are an important consideration when evaluating 
data mining methods on genomic data. Under random splitting, 
an average of 86.8\% of test isolates had close relatives in 
the training set. Although sequence-type splitting reduced 
this overlap, it did not completely separate closely related 
isolates. Family-based splitting eliminated this overlap under 
our MLST-based definition of genetic relatedness.

\textit{Generalizability of association rules:}
The effect of family-based splitting on association rule 
retention varied across bacterial species. A substantial 
decrease was observed in \textit{A. baumannii} and 
\textit{S. aureus}, whereas the changes in \textit{E. coli} 
and \textit{K. pneumoniae} were relatively small. This suggests 
that the extent to which resistance gene associations depend 
on bacterial population structure differs among species.

One possible explanation is that some resistance genes are 
frequently inherited together within particular bacterial 
lineages. Association rules involving these genes may have 
high confidence when closely related isolates appear in both 
the training and test sets but lower confidence when evaluated 
on previously unseen families.

Other resistance genes may occur together because they are 
carried on the same mobile genetic elements or are associated 
with similar selective pressures. Such associations may be 
less dependent on bacterial lineages. However, the gene 
co-occurrence data used in this study do not establish the 
biological mechanisms responsible for these relationships.

These findings suggest that support, confidence, and lift 
alone are not sufficient to determine whether an association 
rule generalizes to genetically distinct bacterial populations.

\textit{Generalizability of resistance prediction:}
The classification results showed different patterns for 
ciprofloxacin and gentamicin. When only acquired resistance 
genes were used, ciprofloxacin prediction was more sensitive 
to the choice of data splitting strategy.

The most notable example was \textit{S. enterica}, where 
random forest achieved 93.1\% balanced accuracy under random 
splitting but only 49.8\% under family-based splitting. The 
confusion matrices showed that the model failed to identify 
resistant test isolates under family-based splitting.

A possible explanation is that acquired resistance genes 
served as indirect indicators of ciprofloxacin resistance 
within particular bacterial lineages. These indicators were 
useful when related isolates appeared in both the training 
and test sets but were less informative for unseen families.

Including point mutations improved ciprofloxacin prediction 
under family-based splitting in all five species. This is 
consistent with the known role of chromosomal mutations in 
fluoroquinolone resistance \cite{hooper2015mechanisms}.

In contrast, gentamicin prediction was less affected by 
family-based splitting, and including point mutations slightly 
reduced it, by 0.8 percentage points on average. This is consistent 
with gentamicin resistance commonly being associated with 
acquired aminoglycoside-modifying enzyme genes 
\cite{ramirez2010aminoglycoside}. Because point mutations are not 
a mechanism of aminoglycoside resistance, the mutation features 
available to the gentamicin models act largely as lineage markers; 
these cease to help, and cost a little accuracy, once whole 
families are held out.

The feature importance analysis further supported this 
interpretation. Point mutations contributed a larger 
proportion of random forest feature importance for 
ciprofloxacin than for gentamicin. However, feature 
importance measures predictive contribution and does not 
establish a causal relationship between a genetic feature 
and antibiotic resistance.

\textit{Implications for model evaluation:}
Random data splitting is not necessarily inappropriate 
when the objective is to predict resistance in isolates 
from previously observed bacterial populations. However, 
when the objective is to predict resistance in previously 
unseen lineages, random splitting may provide overly 
optimistic performance estimates.

Family-based evaluation provides a more appropriate test 
for this objective because it prevents closely related 
sequence types from appearing in both the training and 
test sets.

The differences between cross-validation and held-out test 
performance also demonstrate the difficulty of evaluating 
models when resistant isolates are concentrated within a 
small number of bacterial families. Therefore, both the 
genetic composition and class distribution of the evaluation 
sets should be considered when interpreting model performance.

\subsection{Limitations and Future Work}

This study has several limitations. The lineage-aware experiments 
used subsets of MLST-typed isolates, which may not represent the 
full genetic diversity of the five species, and bacterial families 
were defined from seven-locus MLST profiles, which do not capture 
genome-wide differences. Core-genome MLST, whole-genome SNP 
distances, or phylogenetic trees would give a finer measure of 
relatedness.

Several classification datasets contained few resistant isolates, 
particularly for ciprofloxacin in \textit{S. enterica} and 
\textit{S. aureus}, where family-based test sets held an average of 
six and seven resistant isolates respectively, so estimates for 
these datasets are correspondingly uncertain. Because families 
larger than the target test set were always assigned to the 
training set, family-based evaluation also did not assess 
generalization to every family. Association rule retention was 
computed only over rules whose antecedents occurred in at least 
five test isolates, and therefore describes evaluable rules rather 
than all discovered rules.

Prevalence-based feature selection for association rule mining was 
applied before train-test splitting; although rules were mined from 
training isolates only, the feature set drew on the complete 
dataset. The analysis also used gene presence and absence without 
genomic location, plasmid structure, or gene expression. 
Incorporating these, together with feature selection performed 
within each training set and evaluation on further species, 
antibiotics, and independent datasets, would help establish why 
some resistance gene associations generalize across lineages while 
others do not.

\subsection{Conclusion}

This study investigated the generalizability of antimicrobial 
resistance gene associations and antibiotic resistance 
prediction across five bacterial species. Three data 
splitting strategies were compared: random splitting, 
sequence-type splitting, and family-based splitting.

The results showed that random splitting frequently places 
closely related bacterial isolates in both training and 
test sets. The generalizability of association rules varied 
across species, with substantial decreases in rule retention 
for some species when evaluated on previously unseen families.

For antibiotic resistance prediction, the effect of 
family-based splitting depended on both the antibiotic 
and the genetic features used for classification. Including 
point mutations improved ciprofloxacin prediction on unseen 
families, whereas gentamicin prediction remained comparatively 
stable using acquired resistance genes alone.

Overall, this study demonstrates the importance of accounting 
for bacterial population structure when evaluating genomic 
data mining methods. Evaluating association rules and 
classification models on previously unseen bacterial families 
provides additional information about their generalizability 
that may not be captured by conventional random splitting.

\bibliographystyle{IEEEtran}
\bibliography{references}

\end{document}